\documentclass[10pt,twocolumn,letterpaper,pagebackref,breaklinks,colorlinks,allcolors=cvprblue]{article}

\usepackage[pagenumbers]{cvpr}      

\usepackage{orcidlink}

\definecolor{cvprblue}{rgb}{0.21,0.49,0.74}
\usepackage{placeins}
\newcommand{\ourmethod}{\textit{ContiStyle3D}\xspace}

\def\confName{CVPR}
\def\confYear{2027}
\newcommand{\minisection}[1]{\vspace{0.005in} \noindent {\bf #1}}
\title{ContiStyle3D: Continuous Reference-Guided 3D Stylization with Texture–Color Control}

\author{
Kangneng Zhou$^{1}$ \quad
Tao Wu$^{2}$ \quad
Linxuan Li$^{1}$ \quad
Yang Cheng$^{1}$ \quad
Haixin Liu$^{1}$ \quad \\
Weikun Liu$^{1}$ \quad
Jie Zhang$^{3}$\orcidlink{0000-0001-8219-5590} \quad
Kai Wang$^{4}$ \quad
Yaxing Wang$^{5}$ \quad
 \\
$^{1}$Nankai University 
\quad $^{2}$Computer Vision Center
\quad $^{3}$ Macao Polytechnic University  \\
\quad $^{4}$ City University of Hong Kong (Dongguan)
\quad $^{5}$ Jilin University \\
\\
{}
}

\begin{document}
\maketitle
\begin{abstract}
Disentangling texture and color in 3D stylization remains challenging, as both attributes interact through a shared nonlinear decoder, making independent control difficult. We propose \textbf{\ourmethod}, a novel framework for continuous and disentangled texture-color stylization in TRELLIS structured latent space. Our approach first constructs a texture-enhanced carrier while preserving the source geometry, then independently fits color transformations to the original and textured carriers. The resulting four latent endpoints define an interaction-aware bilinear surface, enabling smooth, continuous control over texture and color while exactly preserving all four endpoint states. Unlike conventional additive interpolation, our formulation explicitly models the interaction between texture and color transformations, allowing the color direction to adapt to varying texture strengths. Extensive experiments across \textbf{TRELLIS.1}, \textbf{TRELLIS.2}, and \textbf{Hunyuan3D 2.1}
demonstrate the generalizability of our approach across different
3D generation backbones, while preserving content structure and
enabling flexible two-attribute stylization.
\end{abstract}


\begin{figure*}[t]
    \centering
    \includegraphics[width=0.99\linewidth]{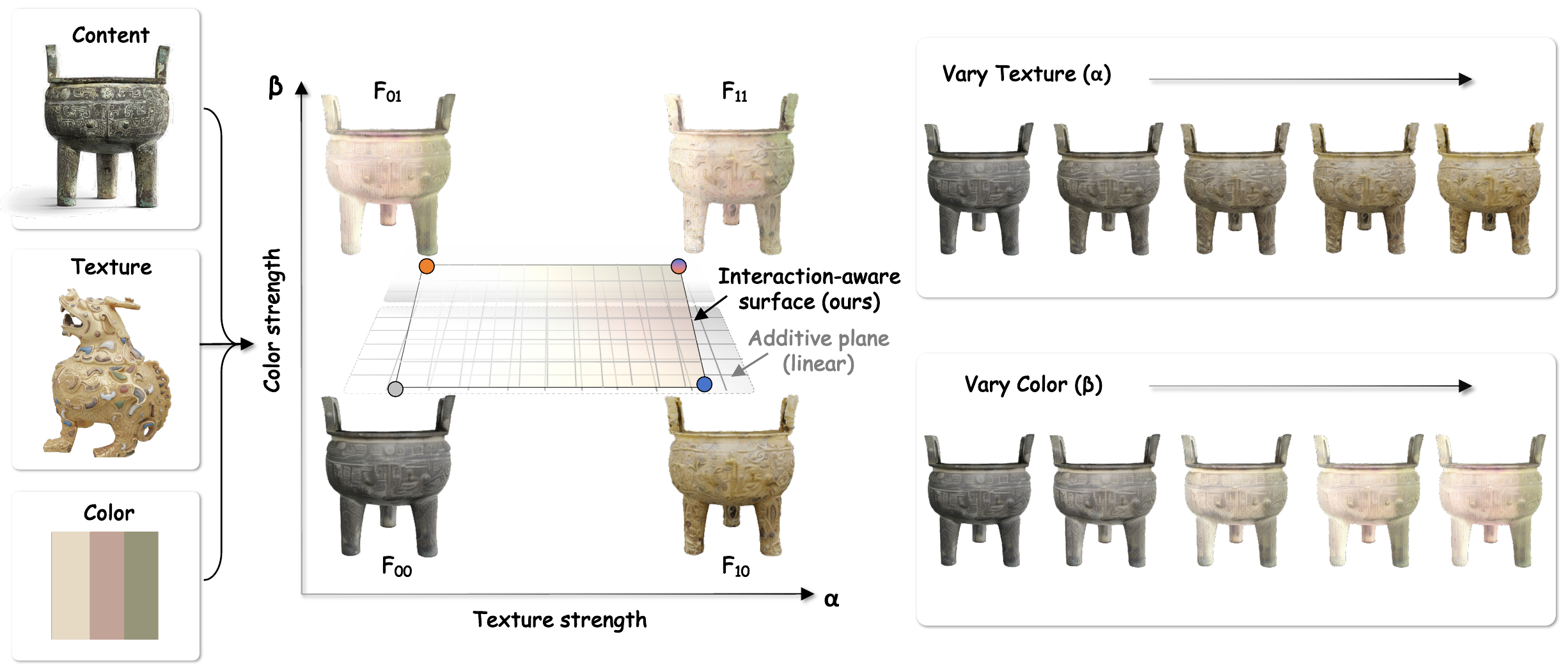}
    \caption{\textbf{Disentangled texture--color stylization with continuous control.}
    Given separate texture and color references, \ourmethod
    constructs four carrier-conditioned endpoints corresponding
    to the source ($F_{00}$), texture-only ($F_{10}$),
    color-only ($F_{01}$), and joint stylization ($F_{11}$).
    An interaction-aware latent surface enables continuous,
    independent control over texture and color strengths,
    as illustrated by the decoded interpolation sequences.
    }
    \label{fig:teaser}
\end{figure*}

\section{Introduction}
\label{sec:introduction}

Reference-guided 3D stylization enables the same object to be adapted
to diverse materials, colors, and visual styles.
Appearance transfer has been extensively explored for radiance fields,
Gaussian representations, and meshes~\citep{zhang2022arf,liu2024stylegaussian,xie2024styletex}.
Recent pretrained 3D generators further enable reference-guided
stylization and manipulation~\citep{qu2025stylesculptor,dide2026}.
However, independently specifying texture and color references does
not necessarily guarantee disentangled control.
In the structured latent space of TRELLIS.1~\citep{xiang2025trellis},
geometry and appearance are jointly represented, allowing color edits
to inadvertently affect local contrast, shading, and geometric details
associated with texture.

A key challenge arises from the interaction between texture and color
transformations. Texture transfer changes the underlying latent state,
meaning that a color displacement learned on the original object may
produce different effects when applied to a textured object.
Consequently, simply combining independently estimated texture and
color directions may fail to preserve their intended attributes.
Moreover, existing structured-latent morphing methods~\citep{sun2026morphany3d}
primarily interpolate between 3D states using a single control
parameter, limiting independent manipulation of multiple attributes.
As illustrated in Fig.~\ref{fig:teaser}, achieving continuous
texture--color control requires explicitly accounting for their
interactions.

To address these challenges, we propose \ourmethod, a novel
framework for continuous texture--color stylization in structured
3D latent space.
Our approach first constructs a texture-enhanced carrier on the
source object's sparse support, preserving local texture details
while suppressing undesired color bias.
We then perform carrier-conditioned color fitting, independently
optimizing color transformations for the original and textured
carriers to encourage attribute preservation.
These operations produce four latent endpoints corresponding to
the original object, texture-only, color-only, and joint stylization.

Building upon these endpoints, we introduce an interaction-aware
bilinear latent surface that enables continuous control over
texture and color through two independent parameters.
Unlike additive composition, our formulation explicitly captures
the difference between color transformations conditioned on
different texture states, allowing the color direction to adapt
to texture strength while exactly recovering all four endpoints.
Intermediate stylizations are generated directly from the latent
surface without additional optimization.

We evaluate \ourmethod across diverse content, texture, and color
references, including experiments on TRELLIS.1, TRELLIS.2,
and Hunyuan3D 2.1.
Our results illustrate the applicability of the proposed framework
across different 3D generation backbones, while component ablations
and continuous-control visualizations examine the contributions
of carrier conditioning and interaction-aware morphing.

Our main contributions are summarized as follows:
\begin{itemize}
    \item We propose a novel carrier-conditioned framework
    for disentangled texture--color stylization in structured 3D
    latent space, enabling selective attribute editing while
    preserving the underlying content.

    \item We introduce an interaction-aware bilinear latent surface
    that models texture-dependent color transformations, enabling
    continuous two-attribute control with exact recovery of all
    four fitted endpoints.

    \item We demonstrate the applicability of our framework across
    TRELLIS.1, TRELLIS.2, and Hunyuan3D 2.1, supported by
    qualitative results and controlled component ablations.
\end{itemize}

\section{Related Work}
\label{sec:related_work}

\minisection{Attribute-specific Stylization.}
Reference-guided appearance transfer has been widely explored
through feature-statistic matching~\citep{gatys2015neuralstyle,
huang2017adain,li2017wct} and attention-based
conditioning~\citep{park2019sanet,ye2023ipadapter,
hertz2024stylealigned}.
These methods provide effective mechanisms for transferring
visual appearance while retaining content information.
Recent approaches further investigate attribute-specific control,
including color-style separation~\citep{agarwal2024colorstyle}.
SADis~\citep{qin2025sadis} disentangles texture and color
using separate references and color--grayscale differences.
However, extending such control to 3D remains challenging
because geometry and appearance are coupled in generative
representations.
Our approach addresses this through carrier-conditioned
editing, where color transformations are fitted relative
to the underlying texture state.

\minisection{3D Appearance Control.}
Reference-guided 3D stylization has been explored across
neural radiance fields, Gaussian representations, and
meshes~\citep{zhang2022arf,liu2023stylerf,
liu2024stylegaussian,xie2024styletex}.
These representations offer different trade-offs between
appearance flexibility and geometric consistency.
ARF-Plus~\citep{li2025arfplus} investigates controllable
perceptual attributes, while StyleSculptor~\citep{qu2025stylesculptor}
and OrnaStyler~\citep{aizawa2026ornastyler} explore
reference-guided manipulation in pretrained 3D generators.
DiDE~\citep{dide2026} enables texture--color disentanglement
in TRELLIS structured latent space through channel-level
separation.
In contrast, \ourmethod performs carrier-conditioned
color fitting on both original and textured states,
accounting for their different color responses and
enabling continuous two-attribute stylization.

\minisection{Structured-Latent Morphing.}
TRELLIS~\citep{xiang2025trellis} provides a structured
latent representation for 3D generation and editing.
MorphAny3D~\citep{sun2026morphany3d} enables continuous
transitions between 3D objects through latent interpolation.
Such approaches demonstrate the potential of structured
latent spaces for generating intermediate 3D states.
However, conventional morphing typically follows a
one-dimensional trajectory without explicitly modeling
interactions between multiple appearance attributes.
Our approach instead constructs four attribute-specific
endpoints on shared sparse support and connects them
through an interaction-aware bilinear latent surface.
This enables continuous texture--color control with
exact endpoint recovery and texture-dependent color
transformations.

\section{Method}
\label{sec:method}

\begin{figure*}[!t]
    \centering
    \includegraphics[width=\textwidth]{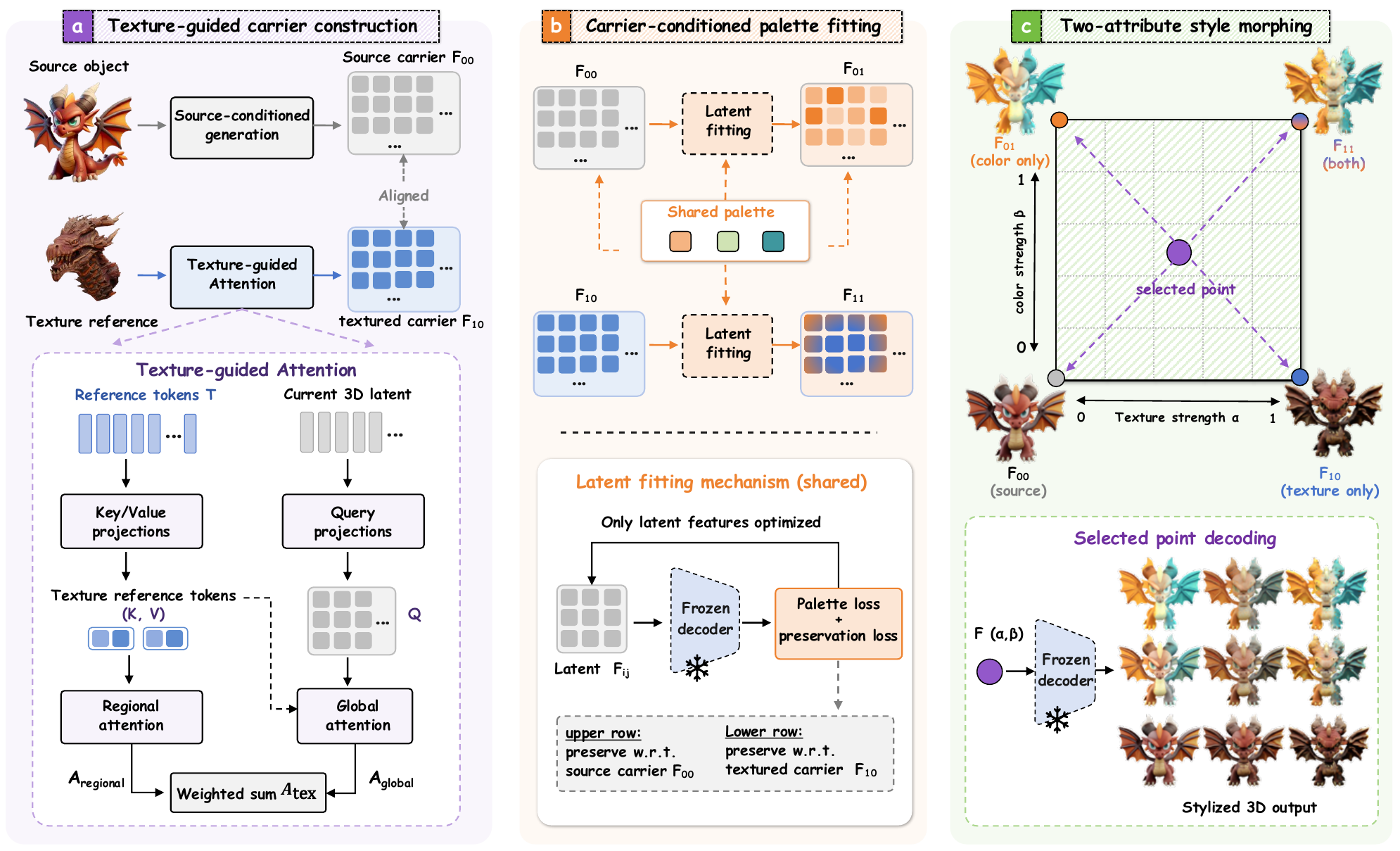}
    \caption{\textbf{Overview of the proposed \ourmethod pipeline.}
    Our framework consists of three stages:
    (1) texture carrier construction, which transfers texture details
    while preserving the source structure;
    (2) carrier-conditioned color fitting, which independently optimizes
    the color-only ($F_{01}$) and joint ($F_{11}$) states using
    their respective carriers ($F_{00}$ and $F_{10}$);
    and (3) two-attribute morphing, which enables continuous control
    over texture and color.
    Only latent features are optimized, while the pretrained
    decoder remains frozen.}
    \label{fig:pipeline}
\end{figure*}

\subsection{Problem and Shared Structured Latents}
\label{sec:preliminaries}

Given a source image $I_s$, a texture reference $I_t$, and a color reference
$I_c$, we seek a family of edited assets
\begin{equation}
\mathcal{O}(\alpha,\beta)=D_S\!\left(F(\alpha,\beta)\right),
\qquad (\alpha,\beta)\in[0,1]^2,
\label{eq:problem_family}
\end{equation}
where $\alpha$ and $\beta$ specify texture and color strength.
TRELLIS first predicts occupied voxel coordinates
$S=\{s_i\}_{i=1}^{N}$ and then samples features
$F\in\mathbb{R}^{N\times d}$ on this support. We write its
image-conditioned sampler and frozen decoder as
$\mathcal{G}_{\theta}$ and $D_S$, respectively, with
\begin{equation}
F=\mathcal{G}_{\theta}(S,E(I),\epsilon),
\label{eq:slat_sampler}
\end{equation}
where $E$ is the frozen image encoder and $\epsilon$ is sampling noise.
The source state $F_{00}$ is sampled using $I_s$.
The texture-only, color-only, and joint states are denoted by
$F_{10}$, $F_{01}$, and $F_{11}$.
All four states use the same support and coordinate ordering, enabling
feature-wise composition without enforcing identical decoded geometry.

We use \emph{texture} for local patterns and relief, including local
chromatic detail, and \emph{color} for palette-level chromatic appearance
and low-frequency luminance. These attributes can overlap perceptually.
Moreover, a nonlinear decoder can respond differently to the same latent
displacement at different states. We therefore fit color edits relative
to each \emph{carrier}, the latent state whose geometry and texture should
be retained during recoloring.

\subsection{Texture Carrier Construction}
\label{sec:texture_carrier}

\minisection{Frequency-selective conditioning.}
We construct the texture carrier $F_{10}$ using a reference that attenuates
global color bias while retaining local luminance and chromatic variation.
Let $\mathcal{P}_{\sigma}$ denote Gaussian smoothing and
$\mathcal{H}_{\sigma}=\operatorname{Id}-\mathcal{P}_{\sigma}$ its
high-pass operator. For a linear RGB-to-luminance map $Y$, we extract
\begin{equation}
\begin{aligned}
H_Y &= \mathcal{H}_{\sigma}\!\left(Y(I_t)\right),\\
H_{\chi} &= \mathcal{H}_{\sigma}(I_t)
 -Y\!\left(\mathcal{H}_{\sigma}(I_t)\right)\mathbf{1},
\end{aligned}
\label{eq:texture_components_main}
\end{equation}
where $\mathbf{1}\in\mathbb{R}^{3}$ broadcasts luminance across RGB.
The chromatic residual has zero luminance before subsequent processing
when $Y(\mathbf{1})=1$.
We reconstruct the conditioning image as
\begin{equation}
\begin{aligned}
\widetilde I_t^Y
 &= \operatorname{clip}_{[r_-,r_+]}
 \!\left(\mu+\lambda_{\ell}\mathcal{N}_Y(H_Y)\right),\\
\widetilde I_t
 &= \operatorname{clip}_{[u_-,u_+]}
 \!\left(\widetilde I_t^Y\mathbf{1}
 +\lambda_{\chi}\mathcal{N}_{\chi}(H_{\chi})\right).
\end{aligned}
\label{eq:texture_reference_main}
\end{equation}
Here $\mathcal{N}_Y$ and $\mathcal{N}_{\chi}$ normalize residuals,
$\mu$ sets a neutral luminance baseline, and
$\lambda_{\ell},\lambda_{\chi}$ control detail strength.
Unlike grayscale conversion, this construction retains chromatic texture
cues while attenuating low-frequency color bias.

\minisection{Reference tokens and regional routing.}
The encoder produces texture-reference tokens from $\widetilde I_t$.
To form routing groups, we $\ell_2$-normalize patch descriptors and
augment them with smoothed luminance, detail response, and normalized
image coordinates at the corresponding patch locations.
Foreground patches are clustered into four appearance groups;
background patches remain unassigned. Prefix tokens are excluded from
group construction. These augmented descriptors determine routing only;
keys and values are computed from the original encoder tokens.
With queries $Q$ from the current sparse latent, we use
\begin{equation}
\begin{aligned}
A_{\mathrm{global}}
 &= \operatorname{softmax}
 \!\left(QK_t^{\top}/\sqrt{d_k}\right)V_t,\\
A_t
 &= (1-\rho)A_{\mathrm{global}}
 +\rho A_{\mathrm{regional}},
\end{aligned}
\label{eq:regional_mix}
\end{equation}
where $d_k$ is the key dimension and
$A_{\mathrm{regional}}$ is the group-routed reference response.
The global branch accesses the full reference, while $\rho$ controls the
regional contribution. Appearance groups are not assumed to be semantic
parts, and image coordinates do not establish 2D--3D correspondences.
Sampling with this conditioning on $S$ yields $F_{10}$ without updating
pretrained weights.

\subsection{Carrier-Conditioned Color Fitting}
\label{sec:carrier_color}

\minisection{Shared initialization.}
Inspired by color--grayscale conditioning in
SADis~\citep{qin2025sadis}, we construct a color residual in the shared
structured latent space. We sample color, grayscale, and neutral
auxiliary states $F_{\mathrm{col}}$, $F_{\mathrm{col},g}$, and
$F_{\mathrm{col},n}$ using matched noise, together with a grayscale
source state $F_{s,g}$. All auxiliary states use the same support and
coordinate ordering as $F_{00}$. Let
\begin{equation}
\begin{aligned}
R_{\mathrm{col}} &= F_{\mathrm{col}}-F_{\mathrm{col},g},\\
R_{\mathrm{gray}} &= F_{\mathrm{col},g}-F_{\mathrm{col},n},\\
R_s &= F_{00}-F_{s,g}.
\end{aligned}
\label{eq:color_pairs}
\end{equation}
We initialize the color displacement as
\begin{equation}
\Delta C_{\mathrm{init}}
=\mathcal{V}(R_{\mathrm{col}},R_{\mathrm{gray}})-R_s,
\label{eq:color_raw_main}
\end{equation}
where $\mathcal{V}$ suppresses gray-to-neutral variation to reduce
luminance leakage. Since the source pair is not trajectory-matched,
this residual is an initialization rather than an exact color factor.

We then smooth the color residual and suppress its component along the
observed high-frequency texture change. With $\mathcal{S}_r$ denoting
smoothing over the sparse support, we define
\begin{equation}
\begin{aligned}
\Delta T &= F_{10}-F_{00},\\
T_H &= \Delta T-\mathcal{S}_{r_t}(\Delta T),\\
\Delta C &= \mathcal{S}_{r_c}(\Delta C_{\mathrm{init}}).
\end{aligned}
\label{eq:residual_smoothing}
\end{equation}
The refined initialization is
\begin{equation}
\begin{aligned}
R_C &= \Delta C-\operatorname{Proj}_{T_H}(\Delta C),\\
\widehat{\Delta C} &= \mathcal{A}(R_C),
\end{aligned}
\label{eq:color_refinement}
\end{equation}
where projection is channel-wise over support locations and
$\mathcal{A}$ denotes the subsequent normalization and RMS rescaling.
This refinement reduces overlap with an observed texture direction;
it does not establish decoder-space independence.

\minisection{Separate targets and fits.}
For each carrier $F_{i0}$, $i\in\{0,1\}$, let
$\mathcal{O}_{i0}=D_S(F_{i0})$.
Both branches start from the same refined displacement but use their own
color targets:
\begin{equation}
\begin{aligned}
F_{i1}^{(0)} &= F_{i0}+\gamma\widehat{\Delta C},\\
C_i^* &= \mathcal{T}(\mathcal{O}_{i0},I_c).
\end{aligned}
\label{eq:color_initialization}
\end{equation}
The target-construction operator $\mathcal{T}$ adapts the requested
palette to the carrier's luminance and shading. Thus the same reference
specifies a common palette request, while the decoder-space targets can
differ. Targets and preservation anchors are computed before fitting
and remain fixed within each branch.

Starting from $F_{i1}^{(0)}$, we optimize only latent features:
\begin{equation}
\begin{aligned}
\mathcal{L}_i(F)
 &= \mathcal{L}_{\mathrm{col}}\!\left(D_S(F),C_i^*\right)\\
 &\quad+\lambda_{\mathrm{pres}}
 \mathcal{L}_{\mathrm{pres}}\!\left(D_S(F),\mathcal{O}_{i0}\right)\\
 &\quad+\lambda_z d(F,F_{i0}).
\end{aligned}
\label{eq:color_fitting}
\end{equation}
The color term seeks the carrier-adapted target, the preservation term
penalizes changes to carrier texture and geometry, and $d$ regularizes
latent deviation. Color matching and preservation are balanced through
the loss weights. The source branch yields $F_{01}$; the texture branch
yields $F_{11}$. Support, pretrained weights, targets, and anchors remain
fixed during optimization.

\minisection{Carrier-relative editing.}
A transferable-offset baseline would set
\begin{equation}
F_{11}^{\mathrm{add}}
=F_{10}+(F_{01}-F_{00}).
\label{eq:additive_endpoint}
\end{equation}
Instead, we fit $F_{11}$ using the target and preservation anchor derived
from $F_{10}$. The shared initialization does not constrain the optimized
color displacements to be equal. Preservation remains soft, so neither
shared support nor decoder penalties guarantee fixed mesh geometry.
Operator definitions and fitting settings are provided in the
supplementary material.

\subsection{Two-Attribute Style Morphing}
\label{sec:morph_surface}

We define the carrier-specific color displacements and their
interaction as
\begin{align}
\Delta C_s &= F_{01}-F_{00},\quad
\Delta C_t=F_{11}-F_{10},
\label{eq:color_displacements}
\\
K &= \Delta C_t-\Delta C_s.
\label{eq:interaction_factor}
\end{align}
Here, $K$ records how the fitted color displacement changes between
the source and texture carriers. The four states define a bilinear
latent surface:
\begin{align}
F(\alpha,\beta)
 &= F_{00}+\alpha\Delta T+\beta\Delta C_s +\alpha\beta K,
\label{eq:morph_surface}\\
 &= (1-\alpha)\big[(1-\beta)F_{00}+\beta F_{01}\big]
 \notag\\
 &\quad+\alpha\big[(1-\beta)F_{10}+\beta F_{11}\big].
\label{eq:bilinear}
\end{align}
This surface recovers all four fitted endpoints and reduces to
additive composition when $K=0$. The correction $\alpha\beta K$
vanishes on the source-adjacent boundaries. At $\alpha=1$, the color
path connects $F_{10}$ to its separately fitted $F_{11}$.

\begin{figure*}[!t]
\centering
\includegraphics[width=\linewidth]{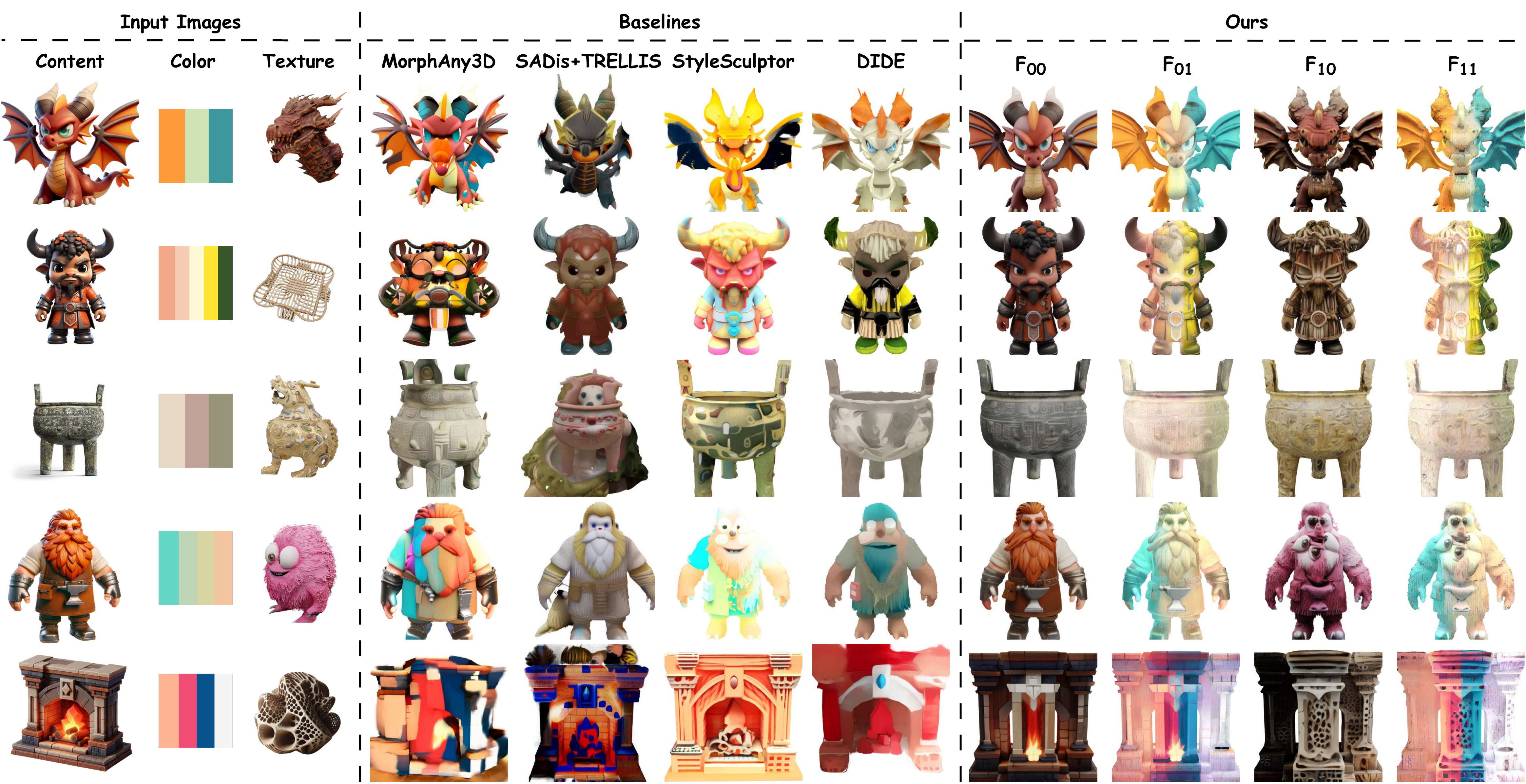}
\caption{\textbf{Qualitative comparison.} Inputs are followed by
MorphAny3D, SADis+TRELLIS, StyleSculptor, DiDE and our four fitted endpoints
$F_{00}$, $F_{01}$, $F_{10}$, and $F_{11}$, corresponding to source,
color-only, texture-only, and joint stylization.}
\label{fig:compares}
\end{figure*}

\begin{table*}[!t]
\centering
\footnotesize
\renewcommand{\arraystretch}{1.1}
\setlength{\tabcolsep}{4pt}
\caption{\textbf{Quantitative comparison with existing methods.}
We evaluate content preservation, color fidelity, and texture
consistency across different 3D stylization approaches.
Arrows indicate the preferred direction, and bold highlights
the best reported result for each metric.}
\label{tab:main_comparison}
\vspace{-2mm}
\begin{tabular*}{0.98\textwidth}{@{\extracolsep{\fill}}lccccccc@{}}
\toprule
& Content & \multicolumn{3}{c}{Color}
& \multicolumn{3}{c}{Texture} \\
\cmidrule(lr){2-2}
\cmidrule(lr){3-5}
\cmidrule(lr){6-8}
Method
& CLIP-I$\uparrow$
& MS-SWD$\downarrow$
& C-Hist$\downarrow$
& VLM-C$\uparrow$
& LPIPS$\downarrow$
& SSIM$\times 10^3\uparrow$
& VLM-T$\uparrow$ \\
\midrule
SADis + TRELLIS
& 0.73 & 18.38 & 0.99 & 37.17 & 0.65 & 116.10 & 18.00 \\
StyleSculptor
& 0.74 & 21.26 & 0.89 & 35.44 & 0.69 & 124.61 & 23.22 \\
MorphAny3D
& 0.71 & 18.31 & 0.91 & 40.05 & 0.65 & 117.21 & 19.72 \\
DiDE
& 0.75 & 20.40 & 0.87 & 70.94 & 0.68
& \textbf{125.19} & 30.72 \\
\midrule
\textbf{\ourmethod}
& \textbf{0.778}
& \textbf{17.50}
& \textbf{0.84}
& \textbf{88.64}
& \textbf{0.64}
& 81.84
& \textbf{31.29} \\
\bottomrule
\end{tabular*}
\vspace{-2mm}
\end{table*}

\minisection{Carrier-dependent color direction.}
The surface satisfies
\begin{equation}
\begin{aligned}
\frac{\partial F}{\partial\beta} = (1-\alpha)\Delta C_s+\alpha\Delta C_t , 
 \frac{\partial^2F}{\partial\alpha\,\partial\beta}= K.
\end{aligned}
\label{eq:carrier_derivatives_main}
\end{equation}

Thus the latent color direction varies linearly with texture strength,
with $K$ given by the mixed finite difference of the fitted anchors.
After fitting, intermediate assets are decoded from the cached
endpoints without resampling or refitting. Endpoint recovery follows
algebraically, while decoded behavior between endpoints requires
empirical evaluation.

\section{Experiments}
\label{sec:experiments}

\subsection{Experimental Setup}
\label{sec:setup}

\minisection{Datasets.}
We collect ten content images, twelve texture references, and fifteen
color palettes from MorphAny3D~\citep{sun2026morphany3d},
StyleSculptor~\citep{qu2025stylesculptor} and DiDE~\cite{dide2026}. Pairing each content image
with every texture reference and assigning palettes cyclically yields
120 triplets. We generate four endpoints per triplet, producing 480
endpoint outputs. Reference-agreement and geometry evaluations use a
ten-triplet subset; component ablations use the same ten inputs.

\minisection{Implementation Details.}
We adopt TRELLIS.1 image-large as our backbone, keeping its
pretrained weights frozen throughout the experiments.
We use a fixed random seed of 20260626.
Sparse-structure, auxiliary SLAT, and texture-carrier sampling
use 8, 8, and 80 steps, respectively.
Color fitting is optimized using Adam~\citep{kingma2015adam}
for 30 iterations.
All component ablations share identical inputs and random seeds
for fair comparison.
Further implementation details are provided in
Appendix.

\minisection{Evaluation Metrics.}
We evaluate canonical-view $256\times256$ renders of $F_{11}$
against the corresponding input references.
Content preservation is assessed using CLIP-I, which measures
cosine similarity between CLIP image embeddings~\citep{radford2021clip}.
Color fidelity is evaluated using five-scale RGB MS-SWD
and the Bhattacharyya distance between HSV histograms
with eight bins per channel (C-Hist), where lower values
indicate better agreement.
Texture fidelity is measured using LPIPS~\citep{zhang2018lpips}
and SSIM against the grayscale texture reference, with
SSIM values scaled by $10^3$ for presentation.
We additionally employ InternVL2.5-8B to assess color
and texture consistency, denoted as VLM-C and VLM-T,
respectively.

\minisection{Baseline Methods.}
We compare \ourmethod against four representative stylization
approaches. SADis~\cite{qin2025sadis} addresses color-texture
disentanglement in 2D; we apply it to the content image and lift
the stylized result to 3D using TRELLIS.
MorphAny3D~\cite{sun2026morphany3d} supports two image inputs
through its dual-target morphing setting, which we use to provide
texture and color references directly.
StyleSculptor~\cite{qu2025stylesculptor} is adapted by introducing
an additional color-reference branch, whose self-attention outputs
are summed with those of the texture branch for style fusion.
DiDE~\cite{dide2026} directly addresses disentangled 3D
stylization through channel partitioning, enabling independent
texture and color transfer.
While DiDE focuses on disentangled style injection,
\ourmethod further enables continuous and interaction-aware
control over both attributes.

\subsection{Experiment Results}
\label{sec:experiment_results}

\begin{figure*}[!t]
\centering
\includegraphics[width=\linewidth]{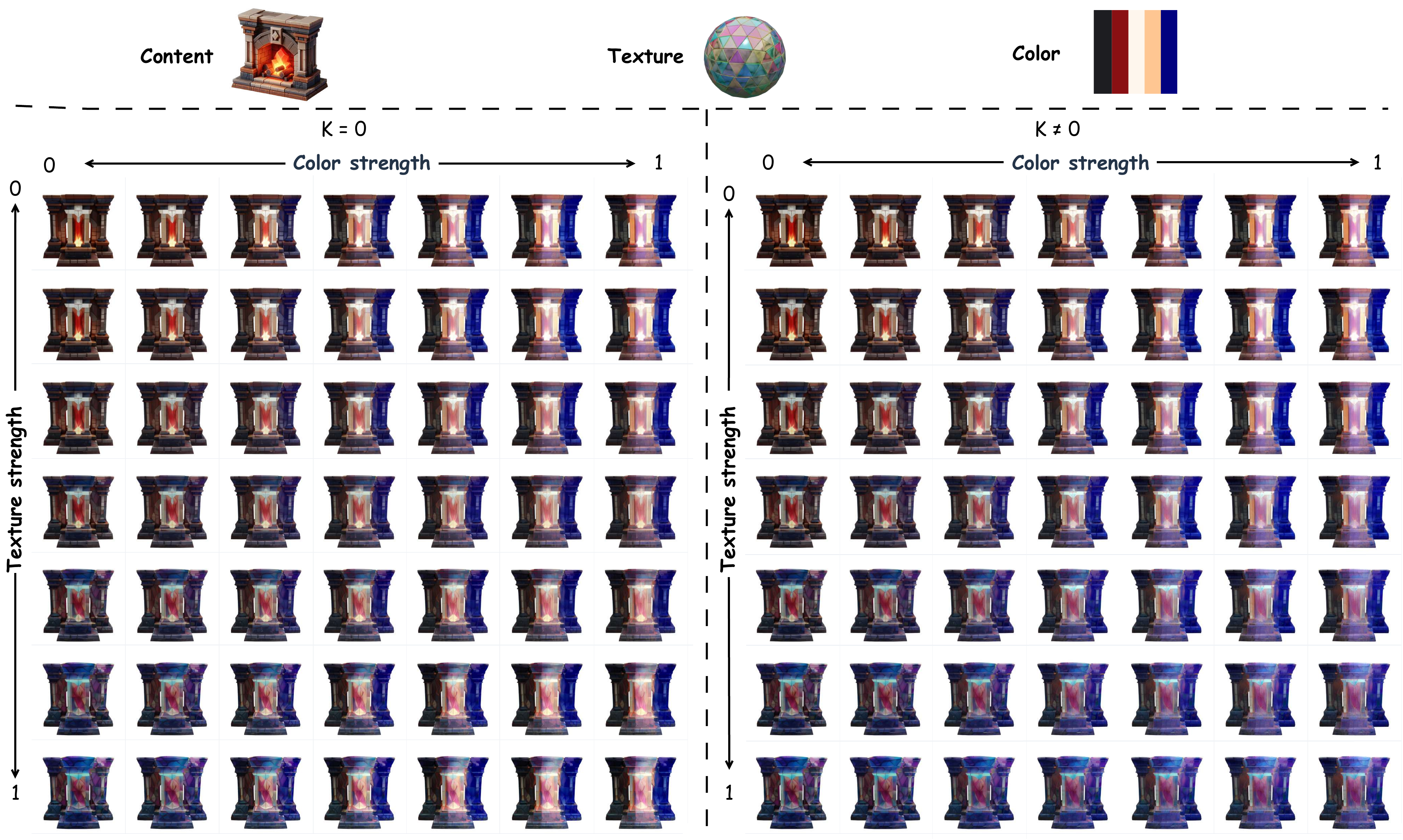}
\caption{\textbf{Single-case interaction comparison.} Additive
($K=0$, left) and interaction-aware ($K\neq0$, right) $7\times7$
grids share three anchors; their joint corners differ by construction.
Texture strength increases downward and color strength rightward.}
\label{fig:continuous_control}
\vspace{-5mm}
\end{figure*}

\minisection{Qualitative comparisons.}
Figure~\ref{fig:compares} and~\ref{fig:continuous_control} compares selected results from MorphAny3D~\cite{sun2026morphany3d},
SADis+TRELLIS\cite{qin2025sadis}, StyleSculptor\cite{qu2025stylesculptor}, and DiDE\cite{dide2026} with our source, color-only,
texture-only, and joint endpoints. In these examples, \ourmethod
achieves the most visually coherent stylization, combining faithful
attribute transfer with strong preservation of the source structure.
MorphAny3D, SADis+TRELLIS, and StyleSculptor do not provide independent
texture and color control, leading to coupled appearance changes.
Although DiDE separates the two attributes, its results exhibit
spatially inconsistent color distributions. Our method produces
more coherent color placement while retaining the desired texture
patterns. Beyond discrete endpoints, \ourmethod enables continuous
stylization through an interaction-aware latent surface, allowing
users to adjust texture and color strengths flexibly.

\minisection{Quantitative Results.}
Table~\ref{tab:main_comparison} compares \ourmethod with existing
3D stylization methods.
\ourmethod achieves the highest content CLIP-I (0.778),
indicating strong content preservation.
For color fidelity, it obtains the lowest MS-SWD (17.50)
and C-Hist (0.84), together with the highest VLM-C (88.64).
Compared with DiDE, these correspond to reductions of 14.2\%
and 3.4\% in MS-SWD and C-Hist, respectively, and a
17.70-point increase in VLM-C.
For texture consistency, \ourmethod achieves the lowest
LPIPS (0.64) and the highest VLM-T (31.29), although its
SSIM (0.08184) is lower than those of the competing methods.
The texture results therefore show a trade-off between
perceptual and semantic agreement and structural similarity.

\begin{table*}[t]
\centering
\small
\renewcommand{\arraystretch}{1.08}
\setlength{\tabcolsep}{3pt}

\vspace{3mm}
\begin{minipage}[t]{0.48\textwidth}
\vspace{0pt}
\caption{\textbf{Normalized shape deviation from the source.}
Entries are $100$ times the normalized distances.
The self-comparison uses independently sampled points
from the same mesh.}
\label{tab:geometry_ours}
\end{minipage}
\hfill
\begin{minipage}[t]{0.48\textwidth}
\vspace{0pt}
\caption{\textbf{Decoded diagnostics for the fireplace example.}
RGB MAE uses values in $[0,255]$ and the union foreground mask,
defined by any channel being below 250. Step means average
42 pairs per direction. Joint deviation is measured against
the rendered fitted anchor $F_{11}$.}
\label{tab:grid_interaction}
\end{minipage}

\par\nointerlineskip
\vspace{-8mm}
\noindent
\begin{minipage}[b]{0.48\textwidth}
\centering
\begin{tabular*}{\linewidth}[b]{@{\extracolsep{\fill}}lcc@{}}
\toprule
Pair & CD$\times10^2\downarrow$ & HD$\times10^2\downarrow$ \\
\midrule
$F_{00}$ vs.\ resampled $F_{00}$ & 1.03 & 2.04 \\
\midrule
Texture $F_{10}$ vs.\ source $F_{00}$ & 1.38 & 6.56 \\
Color $F_{01}$ vs.\ source $F_{00}$ & 1.30 & 5.95 \\
Joint $F_{11}$ vs.\ source $F_{00}$ & 1.44 & 7.37 \\
\bottomrule
\end{tabular*}
\end{minipage}
\hfill
\begin{minipage}[b]{0.48\textwidth}
\centering
\begin{tabular*}{\linewidth}[b]{@{\extracolsep{\fill}}lrrr@{}}
\toprule
Variant
& \shortstack{Texture-step\\MAE}
& \shortstack{Color-step\\MAE}
& \shortstack{Joint-corner\\deviation} \\
\midrule
Full ($K\neq0$) & 8.52 & 8.67 & 0.00 \\
Additive ($K=0$) & 8.77 & 8.99 & 36.40 \\
\bottomrule
\end{tabular*}
\end{minipage}

\end{table*}

\subsection{Ablations}

\minisection{Geometry Preservation.}
\label{sec:geometry}
We compare each edited GLB with its corresponding $F_{00}$ mesh
on the same ten inputs. Meshes are independently centered,
normalized to a unit sphere, and uniformly sampled with
100{,}000 surface points. Chamfer distance (CD) and Hausdorff
distance (HD) quantify source-relative shape deviations,
excluding translation and scale differences.
As shown in Table~\ref{tab:geometry_ours}, color-only editing
yields the smallest deviation, followed by texture-only and
joint editing. CD remains within a narrow range (1.30--1.44),
indicating comparable average deviations across editing branches,
while HD (5.95--7.37) captures differences in worst-case deviations.
These results support the preservation of overall source geometry
during appearance editing. The nonzero self-comparison reflects
independent surface sampling rather than geometric changes.

\minisection{Component Ablations.}
Table~\ref{tab:component_ablation} evaluates each component
on the same ten inputs with fixed random seeds.
Removing texture-reference attention reduces texture CLIP-I
from 0.6505 to 0.6040, while increasing content CLIP-I
from 0.7783 to 0.8291, indicating a trade-off between
texture transfer and source appearance preservation.
It also lowers color MS-SWD to 17.011 but increases
C-Hist to 0.8645, showing mixed effects on color fidelity.
Removing content protection slightly reduces texture CLIP-I
and increases LPIPS and MS-SWD, despite marginal improvements
in content CLIP-I and C-Hist.
Disabling channel overlap yields the highest texture CLIP-I
(0.6508), but lowers content CLIP-I and increases
LPIPS and MS-SWD.
The full model achieves the lowest texture LPIPS (0.6490),
although the differences are small.
Overall, the results reveal complementary effects and
trade-offs among content preservation, texture transfer,
and color fidelity.


\minisection{Continuous Control.}
\label{sec:interaction_results}
Figure~\ref{fig:continuous_control} compares additive composition
($K=0$) with our interaction-aware surface ($K\neq0$) on a example. Each $7\times7$ grid increases texture strength downward
and color strength rightward in steps of $1/6$, using the same
support, decoder, and camera. Both surfaces share $F_{00}$,
$F_{10}$, and $F_{01}$. The correction $\alpha\beta K$ vanishes
when either strength is zero and recovers the independently
fitted $F_{11}$ at the joint corner.

Table~\ref{tab:grid_interaction} reports foreground RGB MAE over
all 42 adjacent pairs per direction. Including $K$ reduces mean
texture-step MAE from 8.77 to 8.52 and color-step MAE from 8.99
to 8.67. Joint-corner deviation decreases from 36.40 to 0.00,
with zero deviation following from endpoint recovery by
construction. These results highlight the role of the interaction term in preserving the fitted joint endpoint and accounting for coupled
texture--color changes across the control surface.

\begin{figure*}[t]
    \centering
    \includegraphics[width=0.98\textwidth]{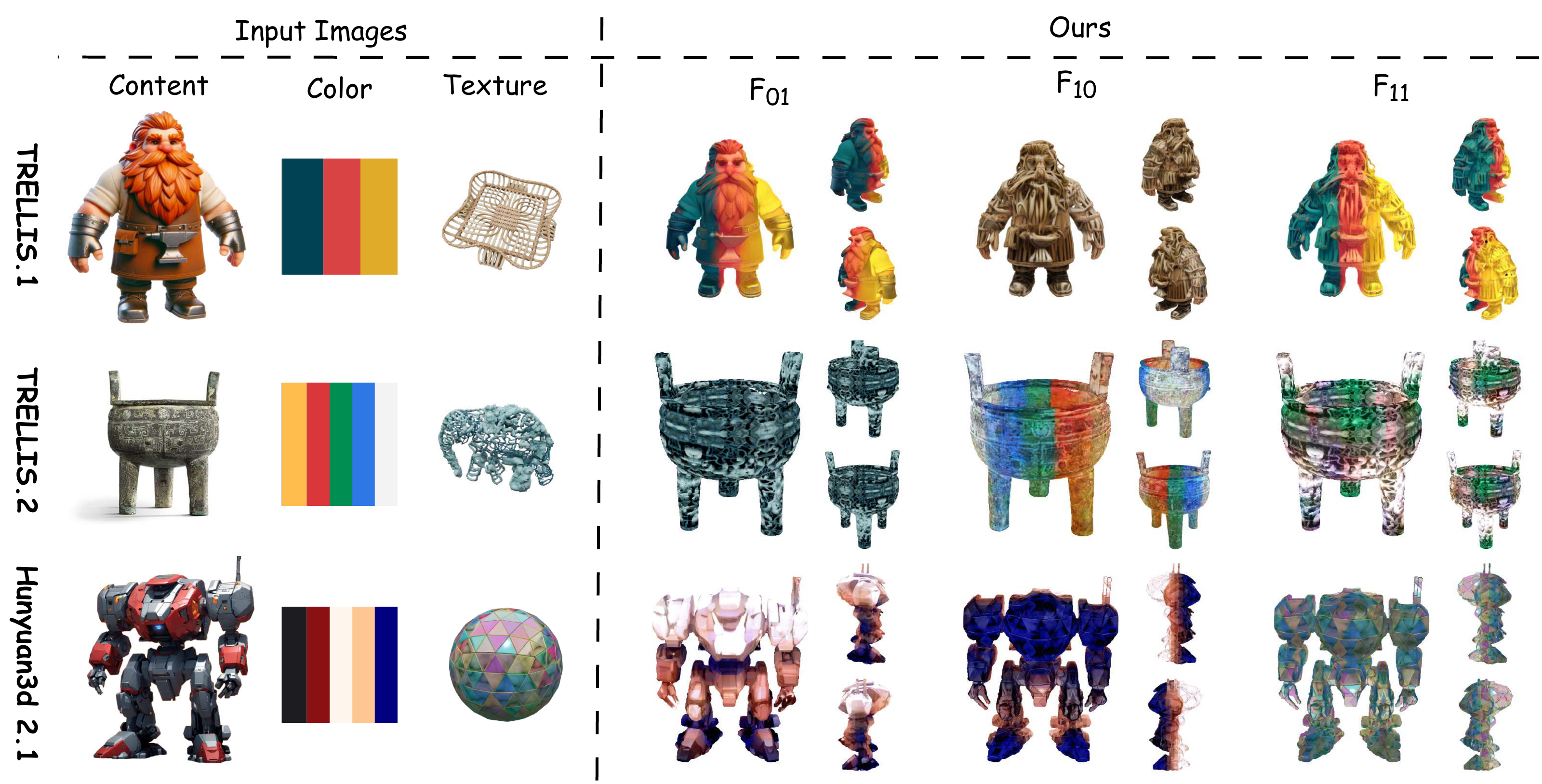}
    \caption{\textbf{Generalization across 3D generation backbones.}
    Qualitative results of \ourmethod on TRELLIS.1, TRELLIS.2,
    and Hunyuan3D 2.1. Our method enables independent texture
    and color control across different backbones, demonstrating
    its transferability beyond the original TRELLIS architecture.}
    \label{fig:model_ada}
    \vspace{-4mm}
\end{figure*}

\begin{table}[!t]
    \centering
    \scriptsize
    \renewcommand{\arraystretch}{1.08}
    \setlength{\tabcolsep}{2.5pt}
    \caption{\textbf{Matched component ablation.}
    All metrics evaluate $F_{11}$ on the same ten inputs.
    Bold indicates the best result.}
    \label{tab:component_ablation}
    \resizebox{\columnwidth}{!}{%
    \begin{tabular}{@{}cccccc@{}}
    \toprule
    & Content & \multicolumn{2}{c}{Texture}
    & \multicolumn{2}{c}{Color} \\
    \cmidrule(lr){2-2}
    \cmidrule(lr){3-4}
    \cmidrule(lr){5-6}
    Variant
    & CLIP-I$\uparrow$
    & CLIP-I$\uparrow$
    & LPIPS$\downarrow$
    & C-Hist$\downarrow$
    & MS-SWD$\downarrow$ \\
    \midrule
    Full
    & 0.7783 & 0.6505 & \textbf{0.6490}
    & 0.8479 & 17.502 \\
    w/o Texture Attn.
    & \textbf{0.8291} & 0.6040 & 0.6506
    & 0.8645 & \textbf{17.011} \\
    w/o Content Prot.
    & 0.7788 & 0.6475 & 0.6496
    & \textbf{0.8465} & 17.739 \\
    Overlap $=0$
    & 0.7732 & \textbf{0.6508} & 0.6504
    & 0.8467 & 17.724 \\
    \bottomrule
    \end{tabular}%
    }
    \vspace{-2mm}
\end{table}

\minisection{Generalization Across 3D Backbones.}
To evaluate the generalizability of \ourmethod beyond
the original TRELLIS backbone, we further adapt it to
TRELLIS.2~\cite{xiang2026native} and
Hunyuan3D 2.1~\cite{hunyuan3d2025hunyuan3d}.
This evaluation examines whether the proposed separation
of texture and color control remains effective when
applied to different 3D generation backbones.

As shown in Fig.~\ref{fig:model_ada}, \ourmethod enables
independent texture and color manipulation on both models.
Texture control transfers reference appearance details
while largely retaining the object's color characteristics,
whereas color control adjusts the color distribution
while preserving recognizable texture patterns.
Combining the two controls produces jointly stylized results
that reflect both reference attributes.
Across these settings, the generated objects retain their
overall shape and recognizable structural components,
suggesting that appearance manipulation does not require
substantial changes to the underlying object structure.
These qualitative results support the applicability of
our disentanglement framework beyond the original TRELLIS
backbone. They further suggest that separating texture
and color provides a useful formulation for controllable
3D stylization across the evaluated generation models.

\section{Discussion and Limitations}
\label{sec:limitations}
\minisection{Scope and remaining comparisons.}
Quantitative evaluation covers one content object; broader coverage, repeated seeds, and matched baselines are needed. Direct-color assignment, shared-residual transfer, and geometry-fixed color optimization should be compared at matched color attainment. Continuous control requires strict-interior evaluation of cross-attribute drift, multiview preservation, and monotonicity, separately from joint-endpoint changes. The appendix summarizes evidence coverage and missing comparisons.

\minisection{Practical limitations.}
Axis-dependent color allocation, soft geometry penalties, and per-instance fitting remain limitations. Fixed sparse support does not guarantee unchanged decoded geometry, nor do two latent coordinates ensure exact disentanglement. Despite frozen weights, texture sampling requires 80 steps and each color endpoint requires 30 fitting iterations. Intermediate states reuse endpoints but still require decoding and export; aggregate runtime remains unreported.

\section{Conclusion}
\label{sec:conclusion}
We presented \ourmethod, a framework for continuous texture--color control in 3D stylization. By fitting color separately around the source and texture-enhanced carriers, our method constructs four aligned latent endpoints and captures their interaction through a bilinear morphing surface. This formulation preserves all four endpoint states and allows the color direction to vary with texture strength, extending conventional additive interpolation. Experiments across TRELLIS.1, TRELLIS.2, and Hunyuan3D 2.1 illustrate its applicability to different 3D generation backbones and its potential for flexible two-attribute stylization.


\section*{Use of Large Language Models}
We used GPT-6.1 sol for three purposes.
(i) \emph{Writing:} to correct grammar and refine the wording
and presentation of the manuscript. The authors reviewed
and edited all resulting text and take full responsibility
for its content.
(ii) \emph{Code development:} to assist in developing
the training, inference, and evaluation code. The authors
reviewed and tested all code developed with LLM assistance
and generated and verified all reported results.
(iii) \emph{Figure preparation:} to assist in creating
and refining figures for the manuscript. The authors
reviewed and verified all figures before inclusion.

\clearpage
\setcounter{page}{1}
\renewcommand{\thepage}{S\arabic{page}}
\maketitlesupplementary

\section{Extended Related Work}
\label{app:related_work}

\subsection{Image Stylization and Attribute Disentanglement}
\label{sec:related_image}

Neural style transfer represents content and style through different statistics of visual features. Gatys et al.~\citep{gatys2015neuralstyle} formulate their recombination as image optimization, while perceptual-loss networks~\citep{johnson2016perceptual} enable feed-forward image transformation. Adaptive instance normalization~\citep{huang2017adain} and whitening and coloring transforms~\citep{li2017wct} transfer reference statistics without restricting inference to a single style. Style-attentional networks~\citep{park2019sanet} additionally model content--style feature interactions. These approaches provide foundations for feature-level transfer, but separating content from style does not automatically separate the texture and color components within style.

Diffusion models~\citep{ho2020ddpm,song2021ddim} and latent diffusion~\citep{rombach2022ldm} provide another setting for reference-conditioned synthesis. IP-Adapter~\citep{ye2023ipadapter} introduces image prompting through decoupled text/image cross-attention. Style Injection~\citep{chung2024styleinjection} adapts diffusion inference for reference stylization, and StyleAligned~\citep{hertz2024stylealigned} shares attention to coordinate style across generated images. InstantStyle~\citep{wang2024instantstyle} investigates content--style separation and selective feature injection. These mechanisms address how a reference influences generation; their separation of content, image prompts, or style should not be conflated with guaranteed independence of color and texture in a decoded 3D asset.

Attribute-specific methods more directly inform our problem. Agarwal et al.~\citep{agarwal2024colorstyle} investigate separate color and style control using feature transformations and LAB-space factorization. SADis~\citep{qin2025sadis} studies separate texture and color references through color--grayscale embedding differences and regularized whitening and coloring transforms. We inherit the principle of paired attribute conditioning rather than claim color differencing as a new operation. Our focus is its realization in a shared 3D latent representation: paired differences initialize an edit, while carrier-relative decoder constraints address changes to geometry and local appearance that feature-space separation alone does not rule out.

\subsection{Reference-Guided 3D Appearance Stylization}
\label{sec:related_3d}

Neural radiance fields~\citep{mildenhall2020nerf} and 3D Gaussian splatting~\citep{kerbl2023gaussians} provide representations in which appearance can be edited and rendered across viewpoints. StylizedNeRF~\citep{huang2022stylizednerf} couples 2D stylization and a radiance-field representation through mutual learning. ARF~\citep{zhang2022arf} optimizes artistic radiance fields using reference features, while StyleRF~\citep{liu2023stylerf} enables zero-shot radiance-field style transfer. These methods address stylization in a shared scene representation rather than independently transforming each rendered view.

Perceptual control within 3D stylization is also established prior art. ARF-Plus~\citep{li2025arfplus} provides controls including color preservation, pattern scale, and spatially selective stylization. StyleGaussian~\citep{liu2024stylegaussian} transfers embedded features and decodes them into stylized Gaussian colors. StyleTex~\citep{xie2024styletex} combines style and geometry guidance for texture generation on a given mesh. Their input assumptions and editable representations differ, but they show that 3D appearance need not be treated as an indivisible factor.

Our setting retains a structured generative latent as the editable state and applies color fitting relative to an already textured carrier. This distinction does not imply that latent editing is inherently preferable to appearance-space editing: modifying only Gaussian colors can keep geometry fixed by construction. Direct color assignment and geometry-fixed Gaussian-color optimization are therefore essential comparisons. The research question is whether carrier-conditioned latent fitting offers a useful preservation--attainment trade-off while retaining a common state for subsequent texture--color morphing.

\subsection{Structured-Latent Generation, Editing, and Morphing}
\label{sec:related_latent}

\begin{table*}[!htbp]
\centering
\small
\caption{Settings used for the completed 120-triplet benchmark. Values are retained from the recorded configuration; see the reporting scope below.}
\label{tab:settings}
\begin{tabular}{@{}ll@{}}
\toprule
Setting & Value \\
\midrule
Backbone / output & TRELLIS image-large / Gaussian \\
Sparse / auxiliary / texture-carrier steps & 8 / 8 / 80 \\
Color optimizer / iterations & Adam / 30 \\
Learning rate / gradient clip & 0.015 / 1.0 \\
Initialization $\gamma$ / target strength & 0.25 / 1.0 \\
$(\lambda_{\mathrm{dc}},\lambda_{\mathrm{ch}},\lambda_{\mathrm{val}})$ & $(6,0.5,2)$ \\
$(\lambda_{\mathrm{det}},\lambda_{\mathrm{geo}},\lambda_z)$ & $(3,2,0.03)$ \\
$(\omega_p,\omega_s,\omega_q,\omega_o)$ & $(2,1,0.35,0.75)$ \\
Decoder-loss voxel resolution & $16^3$ \\
Geometry-preservation mechanism & Soft decoded-field penalties \\
Recorded device & NVIDIA RTX 6000 Ada Generation (48 GB) \\
\bottomrule
\end{tabular}
\end{table*}

Generative 3D modeling provides complementary ways to obtain an editable object state. DreamFusion~\citep{poole2022dreamfusion} and Magic3D~\citep{lin2023magic3d} use pretrained 2D diffusion guidance for 3D optimization. Point-E~\citep{nichol2022pointe} generates point clouds, whereas Shap-E~\citep{jun2023shape} generates conditional implicit representations. Image-conditioned approaches include viewpoint-controlled synthesis in Zero-1-to-3~\citep{liu2023zero123}, single-image reconstruction with LRM~\citep{hong2024lrm}, and the multiview-generation/reconstruction pipeline of InstantMesh~\citep{xu2024instantmesh}. These approaches concern object generation or reconstruction; they do not by their representation choice alone define separate texture and color controls.

TRELLIS~\citep{xiang2025trellis} supplies the structured latent representation and pretrained flow models used in our framework. Rectified flow~\citep{liu2022rectifiedflow} and flow matching~\citep{lipman2022flowmatching} provide the broader vector-field modeling context; our contribution is not a new flow-training objective. Likewise, self-supervised visual representations such as DINO and DINOv2~\citep{caron2021dino,oquab2023dinov2} provide feature foundations for image conditioning and regional reference grouping, not semantic-part correspondence guarantees. Within generative stylization, StyleSculptor~\citep{qu2025stylesculptor} uses cross-3D attention and style-related feature selection for texture and geometry control, making it a close comparison. OrnaStyler~\citep{aizawa2026ornastyler} studies ornament-aware, content-preserving latent editing. We distinguish our carrier-relative color formulation from the broader capabilities of staged or training-free 3D editing.

Structured latents also support transitions between objects. MorphAny3D~\citep{sun2026morphany3d} blends source and target latent features within attention mechanisms to construct morphing sequences. Our control domain instead spans texture and color strengths on one shared sparse support. Four attribute-specific endpoints supply two carrier-conditioned color displacements, whose difference is retained in a bilinear surface. The distinction is the organization of these edits into an interpretable two-attribute domain, not the invention of bilinear interpolation or a claim that independently executed edit operators commute.
\FloatBarrier

\section{Implementation Details}
\label{app:implementation}
\subsection{Detail-Oriented Reference Preparation}
\label{app:texture}
The main text defines the frequency-selective transform and distinguishes grouping descriptors from attention tokens. Here we expand the preprocessing steps and enlarge the reference-preparation part of the supplied vector diagram. The grouping features route reference tokens; they are not substituted for the original tokens in the key/value projections.

\minisection{Frequency-selective preparation.}
Equations~(\ref{eq:texture_components_main})--(\ref{eq:texture_reference_main}) in the main text specify the complete high-pass decomposition and neutral-reference reconstruction. $H_Y$ retains local luminance contrast, whereas $H_\chi$ subtracts the luminance contribution from the RGB residual. The two normalized residuals are scaled separately before clipping. Thus the construction does not simply discard all chromatic information: local color variations can remain part of the transferred texture.

\begin{figure}[!t]
\centering
\includegraphics[width=0.99\linewidth]{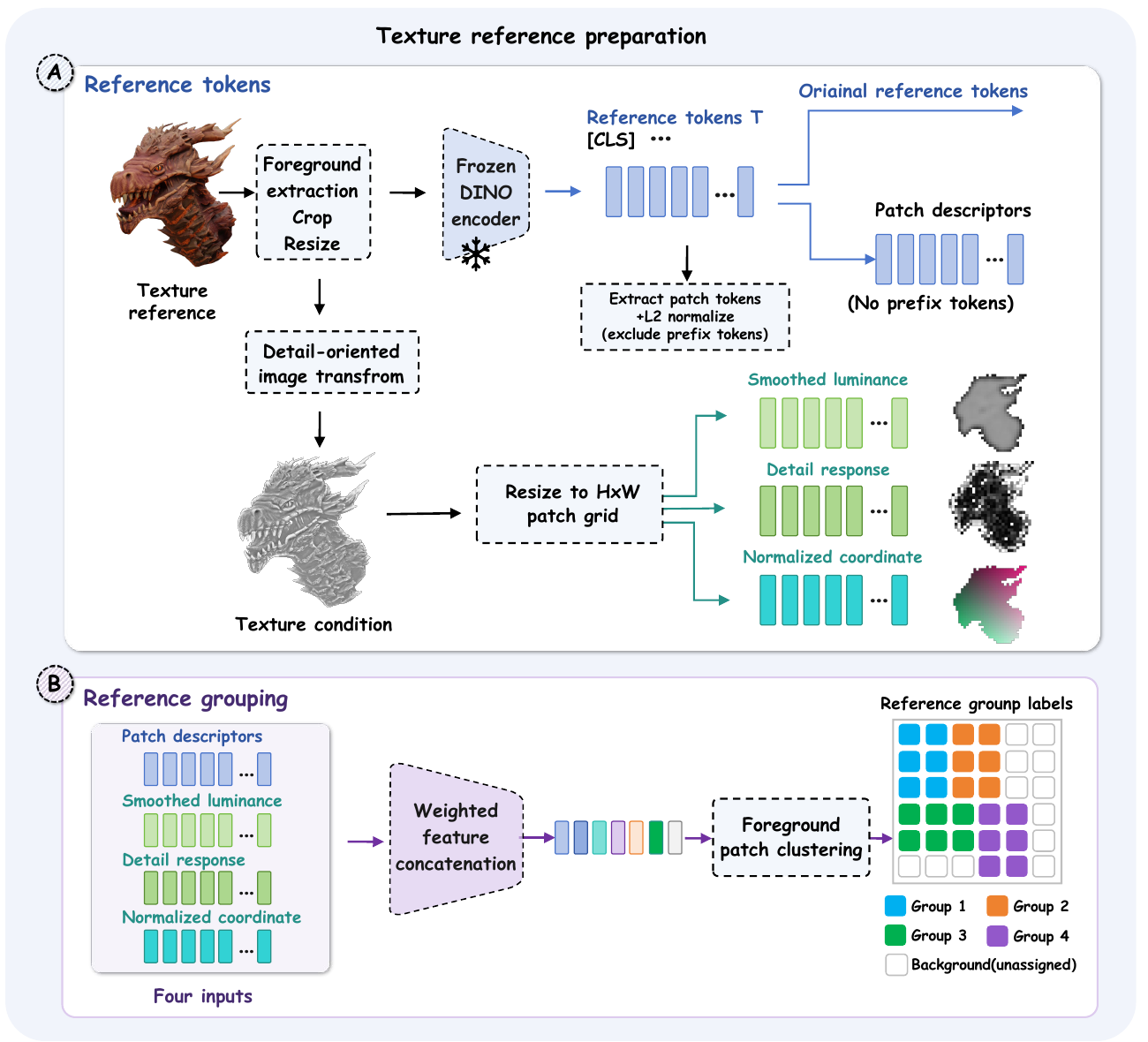}
\caption{\textbf{Enlarged reference preparation and grouping.} This is panel a of the original pipeline, shown separately to keep its token and descriptor pathways readable. Patch descriptors exclude prefix tokens; the grouping inputs combine descriptors, smoothed luminance, detail response, and coordinates. Grouping does not imply semantic-part correspondence.}
\label{fig:reference_detail}
\end{figure}

\minisection{Token and descriptor pathways.}
Figure~\ref{fig:reference_detail} expands foreground extraction, cropping, resizing, and reference grouping. Patch descriptors exclude prefix tokens and are aligned with the luminance, detail, and coordinate cues on the same image patch grid. The descriptor concatenation defines groups; it does not replace the original reference tokens used for attention keys and values. The spatial cues refer to the reference image, not known correspondences with semantic 3D parts. The recorded settings and remaining implementation specifications are collected in Sec.~\ref{app:settings}.

\subsection{Color-Residual Initialization}
\label{app:color}
These equations specify the shared initialization used before the two independent fits in Sec.~\ref{sec:carrier_color}. They do not replace carrier-relative optimization or imply globally disentangled color coordinates.

\minisection{Color Residual Estimation.}
Following paired color--grayscale conditioning~\citep{qin2025sadis}, we sample auxiliary color, grayscale, and neutral latents $F_{\mathrm{col}}$, $F_{\mathrm{col},g}$, and $F_{\mathrm{col},n}$ using matched noise, together with a grayscale source latent $F_{s,g}$. We estimate an initial color displacement as
\begin{equation}
\Delta C_{\mathrm{init}}
=
\mathcal{V}
\left(
F_{\mathrm{col}}-F_{\mathrm{col},g},
F_{\mathrm{col},g}-F_{\mathrm{col},n}
\right)
-
\left(
F_{00}-F_{s,g}
\right),
\label{eq:color_raw}
\end{equation}
where $\mathcal{V}$ suppresses variation associated with the gray-to-neutral change, reducing luminance leakage. Since $F_{00}$ is not exactly paired with $F_{s,g}$ under the same sampling trajectory, $\Delta C_{\mathrm{init}}$ provides an initialization rather than an exact color factor.

\minisection{Texture-Aware Residual Refinement.}
The initial color displacement may still contain texture-related components. We compute the observed texture displacement as $\Delta T=F_{10}-F_{00}$ and extract its high-frequency component as
$T_H=\Delta T-\mathcal{S}_{r_t}(\Delta T)$,
where $\mathcal{S}_{r_t}$ denotes local smoothing over the sparse SLAT support. Similarly, we smooth the initial color displacement as
$\Delta C=\mathcal{S}_{r_c}(\Delta C_{\mathrm{init}})$.

We then suppress the component of $\Delta C$ aligned with the observed texture variation:
\begin{equation}
\widehat{\Delta C}
=
\Delta C
-
\operatorname{Proj}_{T_H}(\Delta C).
\label{app:color_refinement}
\end{equation}
Here, $\operatorname{Proj}_{T_H}(\Delta C)$ denotes the projection of the color displacement onto the high-frequency texture direction. In practice, the projection is performed channel-wise, followed by normalization and RMS rescaling; implementation details are provided in the Appendix.

The refined color displacement is used to initialize the two color-editing branches:
\begin{equation}
F_{01}^{(0)}
=
F_{00}
+
\gamma \widehat{\Delta C},
\qquad
F_{11}^{(0)}
=
F_{10}
+
\gamma \widehat{\Delta C},
\label{app:color_initialization}
\end{equation}
where $\gamma$ controls the initialization strength.

\subsection{Recorded Settings and Reporting Scope}
\label{app:settings}

\minisection{Available implementation description.}
Regional guidance combines reference appearance and spatial descriptors with an attention response from grouped reference tokens. Sparse smoothing and channel-wise projection refine the color residual, followed by normalization and RMS rescaling. Decoder-space color targets adapt palette distributions to the current carrier's luminance and shading; only latent features are fitted.

\minisection{Details requiring executable specification.}
The retained manuscript does not fully specify the normalization operators $\mathcal{N}_Y,\mathcal{N}_\chi$, the implementation of $\mathcal{V}$, the sparse smoothing/projection neighborhood, or the palette extraction and spatial-assignment routine. The recorded configuration also lists loss subweights $(\lambda_{\rm dc},\lambda_{\rm ch},\lambda_{\rm val},\lambda_{\rm det},\lambda_{\rm geo})$ and $(\omega_p,\omega_s,\omega_q,\omega_o)$ without complete subterm definitions. These values are retained for traceability, not presented as a complete executable specification. The evaluated channel-overlap switch belongs to the recorded texture-carrier implementation; it should not be read as evidence for a globally disjoint partition of texture and color channels.

\FloatBarrier
\section{Latent Surface Identities}
\label{app:surface}
The interaction construction in Sec.~\ref{sec:morph_surface} can be expanded without assumptions on the nonlinear decoder:


\begin{equation}
\label{eq:bilinear_supp}
\begin{aligned}
F(\alpha,\beta)
&= F_{00}+\alpha(F_{10}-F_{00})
   +\beta(F_{01}-F_{00})\\
&\quad+\alpha\beta(F_{11}-F_{10}-F_{01}+F_{00})\\
&= (1-\alpha)(1-\beta)F_{00}
   +\alpha(1-\beta)F_{10}\\
&\quad+(1-\alpha)\beta F_{01}
   +\alpha\beta F_{11}.
\end{aligned}
\end{equation}

Substitution at $(\alpha,\beta)\in\{0,1\}^2$ yields the four fitted endpoints. The latent derivatives are
\begin{equation}
 \frac{\partial F}{\partial\beta}=\Delta C_s+\alpha K,\qquad
 \frac{\partial F}{\partial\alpha}=\Delta T+\beta K,\qquad
 \frac{\partial^2F}{\partial\alpha\,\partial\beta}=K.
\end{equation}
Thus $K$ is the mixed finite difference of the four anchors and the mixed derivative of their bilinear surface. It is not a measured semantic interaction in decoded image space. The additive comparator omits $\alpha\beta K$, so the two latent surfaces differ by exactly that amount and agree wherever $\alpha=0$ or $\beta=0$. At $(1,1)$ their difference is $K$.

\minisection{Decoded interpretation.}
A deterministic decoder evaluated at an identical fitted corner gives the corresponding fitted output. Interior changes are mediated by the decoder: even a smooth latent path need not be perceptually monotone or preserve geometry. The identities above therefore justify endpoint recovery and coordinate-dependent latent directions, not independent editing operators, perceptual path independence, or a quality advantage over other interpolation schemes.

\FloatBarrier
\section{Contextual Cross-Method Results}
\label{app:context}
Table~\ref{tab:main_comparison} in Sec.~\ref{sec:experiment_results} reports the complete recorded cross-method reference-agreement results. This appendix clarifies their interpretation and retains the external geometry rows. Different evaluation samples and incompletely matched implementation details prevent a controlled cross-method ranking; no cross-method best-value highlighting is used.

The SSIM values in Table~\ref{tab:main_comparison} retain their original $\times10^3$ display scale; our displayed value 81.84 corresponds to an unscaled SSIM of 0.08184. VLM-C and VLM-T are reproduced as recorded, but the evaluator identity, prompt, scoring scale, and aggregation protocol are not specified in the available manuscript. They therefore do not support a calibrated quantitative claim.

\begin{table}[!htbp]
\centering
\small
\caption{Contextual geometry-preservation distances ($\times10^{-2}$; lower is better). Our three edited endpoints are compared with their generated $F_{00}$ meshes on 10 triplets using 100{,}000 sampled points per mesh. External rows use a different evaluation set and incompletely matched implementations; no cross-method ranking is implied.}
\label{tab:geometry_distance_context}
\setlength{\tabcolsep}{5pt}
\begin{tabular}{@{}lcc@{}}
\toprule
Method & Chamfer distance $\downarrow$ & Hausdorff distance $\downarrow$ \\
\midrule
MorphAny3D & 198.52 & 44.50 \\
SADis & 18.17 & 41.59 \\
StyleSculptor & 17.91 & 8.38 \\
\midrule
Ours--Texture ($F_{10}$) & 1.38 & 6.56 \\
Ours--Color ($F_{01}$) & 1.30 & 5.95 \\
Ours--Joint ($F_{11}$) & 1.44 & 7.37 \\
\bottomrule
\end{tabular}
\end{table}

For our endpoint rows, Sec.~\ref{sec:geometry} defines the unit-sphere normalization and point sampling. The original external row label ``SADis'' is retained verbatim here, whereas the visual comparison uses ``SADis+TRELLIS''; without a matching protocol record these labels should not be assumed interchangeable. The relatively large external Chamfer values should be checked for distance definition, normalization, and units before any comparison is made.

\FloatBarrier
\section{Evaluation Limitations and Required Comparisons}
\label{app:limitations}
Table~\ref{tab:coverage} summarizes the distinct scopes of generation, quantitative evaluation, and control diagnostics.

\begin{table*}[!htbp]
\setlength{\abovecaptionskip}{4pt}
\centering\small
\caption{\textbf{Evidence coverage.} Generation success, quantitative evaluation, and control-grid diagnostics have different scopes and must not be conflated.}
\label{tab:coverage}
\begin{tabular}{@{}lll@{}}
\toprule
Evidence & Scope & Evaluated output \\
\midrule
Generation / export & 120 balanced triplets & All four endpoints (480 GLBs) \\
Reference agreement & 10 triplets, one content & Joint endpoint $F_{11}$ \\
Geometry distances & Same 10 triplets & $F_{10},F_{01},F_{11}$ vs.\ $F_{00}$ \\
Implementation ablations & Same 10 triplets & Joint endpoint $F_{11}$ \\
Interaction ablation & One fireplace case & Two $7\times7$ decoded grids \\
Additional control grid & One bull case & One $7\times7$ decoded grid \\
\bottomrule
\end{tabular}
\end{table*}

The endpoint benchmark records 120 completed triplets and 480 exported GLBs. Its ten-triplet quantitative subset and one-case interaction comparison do not establish broad comparative superiority or exact disentanglement. The 25 strict interior points in the fireplace case differ by $13.07\pm7.35$ foreground RGB levels after removing $K$, while the joint corner differs by 36.40. These are changes between variants, not improvements against reference targets.

The central carrier-conditioning hypothesis requires shared-residual, direct-color, and geometry-fixed Gaussian-color baselines at matched color attainment. Their corresponding images and scores are not available for the reported split, so no placeholder values are provided. Direct ablations should isolate carrier-relative fitting, residual refinement, and regional guidance, rather than infer their effects from the available texture-carrier switches.

For continuous control, a reference-based evaluation should separately report strict-interior performance and the fitted joint endpoint, because the additive comparator changes the latter by construction. Cross-axis drift, target attainment, perceptual monotonicity, and multiview depth/silhouette preservation need evaluation over more objects and views. Repeated seeds and runtime measurements are also needed to assess robustness and practical editing cost. These gaps are limitations of the available evidence, not additional experiments claimed by this manuscript.

\section{Additional Qualitative Results}
\label{app:visuals}
\minisection{Carrier-conditioned endpoint examples.}
\label{app:endpoint_examples}
Figure~\ref{fig:endpoints} shows additional endpoint examples for the separate carrier-relative fits in Sec.~\ref{sec:carrier_color}.

\par\smallskip\noindent\begin{minipage}{\linewidth}
\centering
\includegraphics[width=0.99\linewidth]{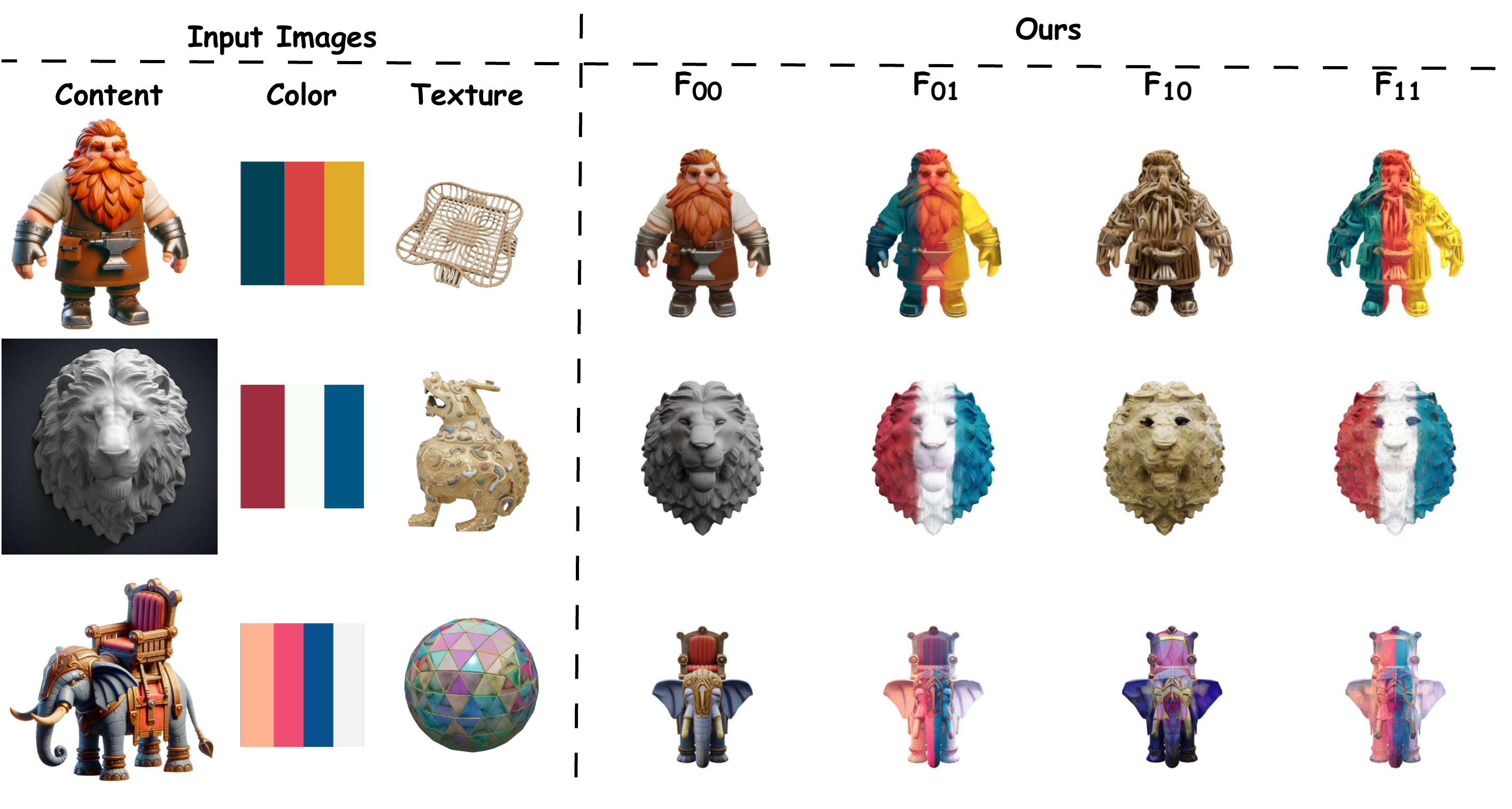}
\captionof{figure}{\textbf{Four aligned endpoints from separate carrier-relative fits.} A character, an excavator, and a lion-head object are shown with their content, texture, and palette references. Endpoint order is $F_{00}$, $F_{10}$, $F_{01}$, and $F_{11}$, as labeled in the supplied asset.}
\label{fig:endpoints}
\end{minipage}\par\smallskip

\minisection{Continuous control example.}
Figure~\ref{fig:bull_grid} provides an additional $7\times7$ example using a bull character, woven-chair texture, and five-color palette. References are shown at the left. Color increases to the right and texture downward; all 49 cells are Gaussian-decoder renders of latent states sampled at increments of $1/6$, not image blends. This case is not included in the single-case numerical interaction ablation. It illustrates a second object's control range but does not test monotonicity or reference attainment quantitatively.

\par\smallskip\noindent\begin{minipage}{\linewidth}
\centering
\includegraphics[width=0.99\linewidth]{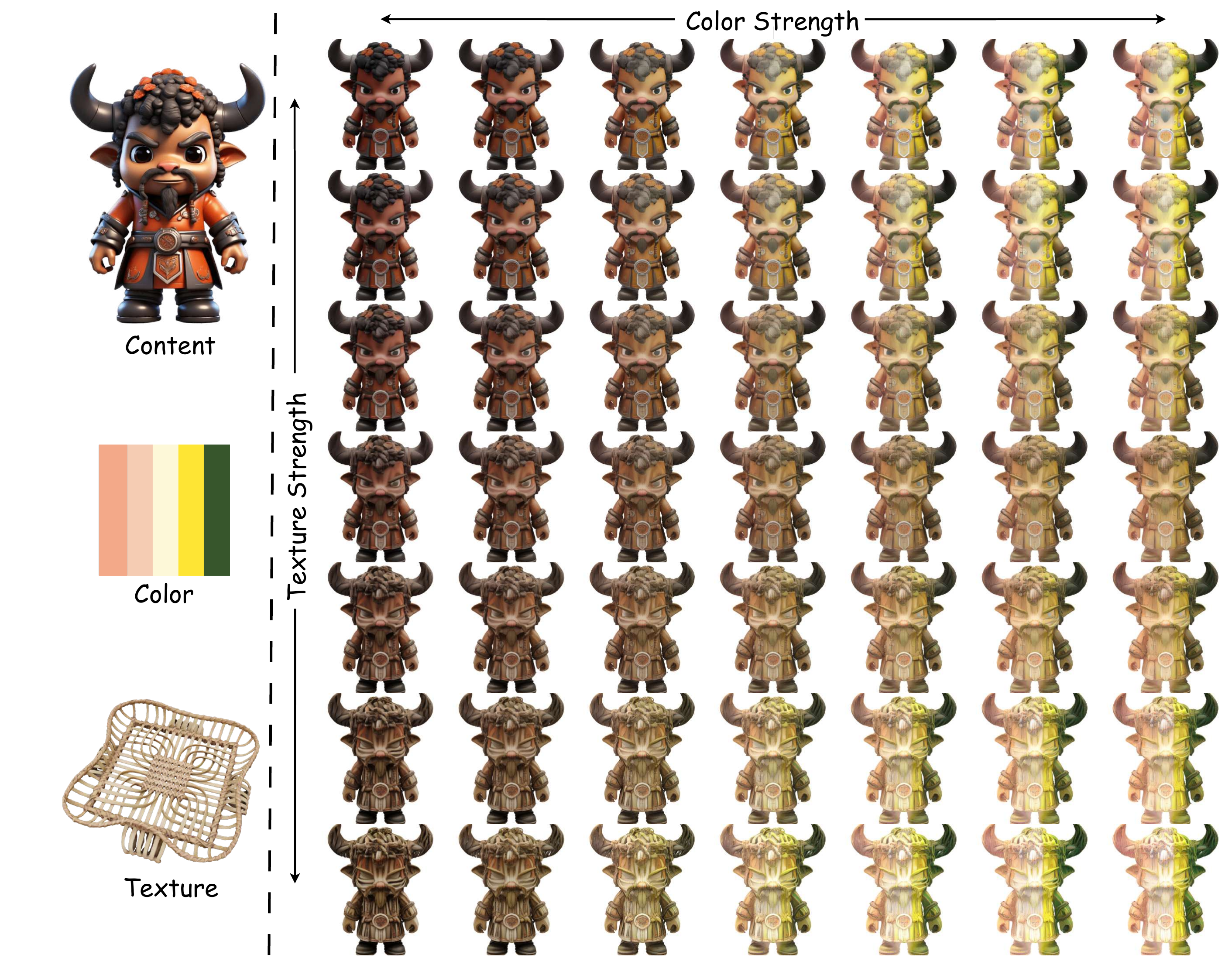}
\captionof{figure}{\textbf{Additional two-axis control example.} The bull grid samples texture and color coordinates in steps of $1/6$. Inputs occupy the left strip. The figure is a qualitative example, not a second quantitative interaction ablation.}
\label{fig:bull_grid}
\end{minipage}\par\smallskip

{
    \small
    \bibliographystyle{ieeenat_fullname}
    \bibliography{main}
}

\end{document}